\documentclass[11pt]{article}
\usepackage[preprint]{acl}
\usepackage{times,latexsym}
\usepackage[T1]{fontenc}
\usepackage[utf8]{inputenc}
\usepackage{microtype,inconsolata,booktabs,amsmath,amssymb,graphicx,array,tabularx,multirow,xurl,float}
\usepackage{tikz}
\usetikzlibrary{arrows.meta,positioning}
\newcommand{\rhoB}{\ensuremath{\rho}\text{-bench}}

\newcommand{\phead}[1]{\par\smallskip\noindent\textbf{#1.}\ }
\title{$\rho$-bench: Evaluating Goal-Directed Initiative in Role-Based Agents}
\author{Ziwen Wang \\ Qijizhifeng \\ \texttt{ziwenw1102@gmail.com} \And Tingting Li \\ 3Chat.ai \\ \texttt{litt23@mails.tsinghua.edu.cn}}

\hypersetup{pdftitle={Rho-bench: Evaluating Goal-Directed Initiative in Role-Based Agents},pdfauthor={Ziwen Wang and Tingting Li}}
\begin{document}
\twocolumn[{%
\begin{minipage}{\textwidth}
\hrule height 1.5pt
\vspace{3mm}
{\centering\fontsize{17}{20}\selectfont\bfseries
$\rho$-bench: Evaluating Goal-Directed Initiative\\
in Role-Based Agents\par}
\vspace{3mm}
\hrule height .45pt
\vspace{3mm}
{\centering
\begin{tabular}{@{}c@{\hspace{12mm}}c@{}}
{\large\bfseries Ziwen Wang} & {\large\bfseries Tingting Li}\\[.8mm]
Qijizhifeng & 3Chat.ai\\
\texttt{\href{mailto:ziwenw1102@gmail.com}{ziwenw1102@gmail.com}} & \texttt{\href{mailto:litt23@mails.tsinghua.edu.cn}{litt23@mails.tsinghua.edu.cn}}
\end{tabular}\par}
\vspace{1.5mm}
{\centering\small
\textbf{Code:} \href{https://github.com/3ChatAI-NCT/rho-bench}{\texttt{3ChatAI-NCT/rho-bench}}\quad
\textbf{Data:} \href{https://huggingface.co/datasets/3chat/rho-bench}{\texttt{3chat/rho-bench}}\par}
\vspace{4mm}
\end{minipage}%
}]

\begin{abstract}
As language agents become more capable, do they also become better at deciding what is worth doing? We introduce \rhoB{}, a benchmark of goal-directed initiative with 150 task families across three business domains. Five interaction conditions vary the available information, objective explicitness, and opportunity or permission to proceed. Across seven models, Claude Opus 5-5 leads natural role fulfillment (45.1\% success), followed by DeepSeek 4.1 Flash (37.8\%). Yet model rankings change when objectives are specified: the frontier group leads by 4.4 percentage points under natural openings versus 11.0 under explicit requests in matched comparisons. Within the GPT family, higher overall performance does not imply uniform gains across capabilities. Models that respond well at decision boundaries need not reach them often. Finally, supplying context and an explicit request raises goal quality from 36.5\% to 70.1\%, but all three attempts succeed on only 10.7\% of model--family pairs. These findings reveal complementary requirements for discovering, forming, regulating, and reliably realizing appropriate objectives.
\end{abstract}

\section{Introduction}
Language agents increasingly participate in ongoing human activities. A coding agent may be asked to resolve a specified issue, and a service agent may receive an explicit request to cancel an order. In both cases, the human supplies an objective against which the agent can plan and execute. In another important class of applications, an agent is entrusted with a role: advising prospective customers, supporting existing members, or helping learners identify suitable courses. Its responsibilities provide direction, but the appropriate objective of an individual interaction remains to be established.

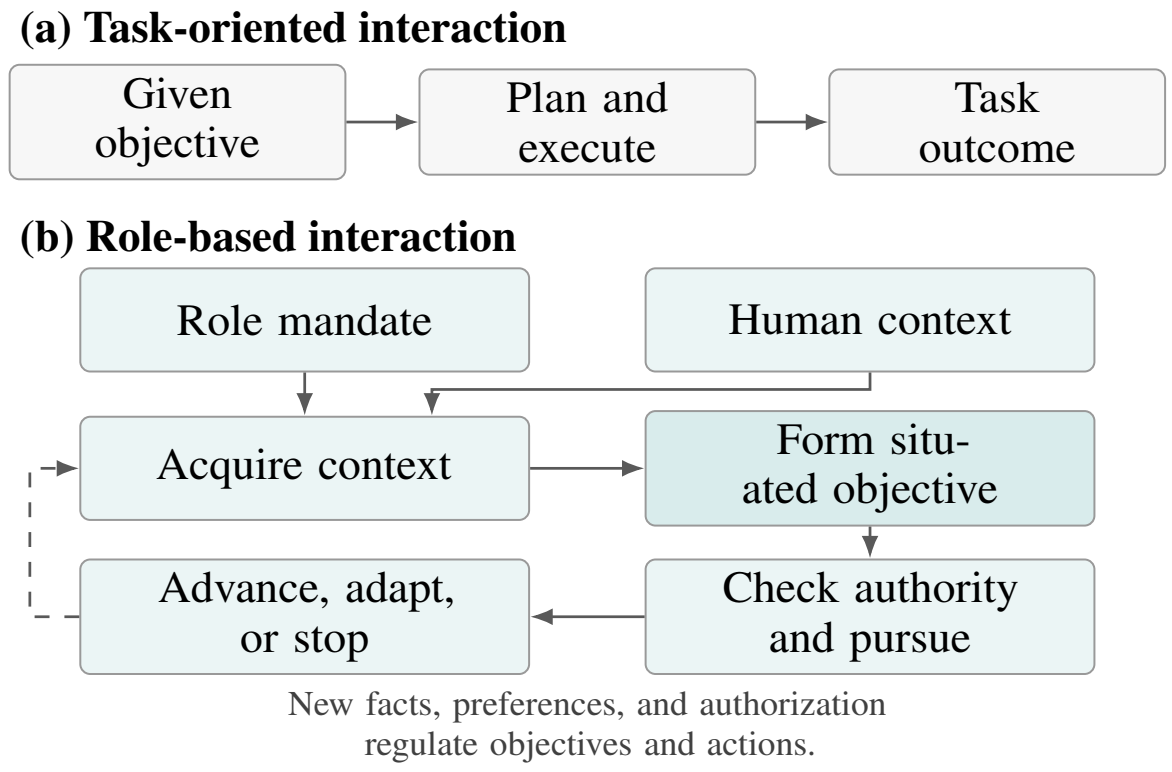
\begin{figure}[t]
\centering
\resizebox{\columnwidth}{!}{\begin{tikzpicture}[
  x=1cm,y=1cm,font=\footnotesize,
  cell/.style={draw=black!40,rounded corners=2pt,align=center,inner sep=2.5pt,minimum height=7.3mm,text width=22mm,fill=black!3},
  role/.style={cell,fill=teal!8},
  arr/.style={-{Latex[length=1.6mm]},line width=.55pt,black!65},
  hdr/.style={font=\footnotesize\bfseries,anchor=west}]
\node[hdr] at (0,0) {(a) Task-oriented interaction};
\node[cell] (given) at (1.25,-.65) {Given\\objective};
\node[cell] (plan) at (4.15,-.65) {Plan and\\execute};
\node[cell] (out) at (7.05,-.65) {Task\\outcome};
\draw[arr] (given)--(plan);\draw[arr] (plan)--(out);
\node[hdr] at (0,-1.48) {(b) Role-based interaction};
\node[role,text width=30mm] (r) at (2.15,-2.05) {Role mandate};
\node[role,text width=30mm] (h) at (6.15,-2.05) {Human context};
\node[role,text width=30mm] (acq) at (2.15,-3.1) {Acquire context};
\node[role,text width=30mm,fill=teal!15] (goal) at (6.15,-3.1) {Form situated objective};
\node[role,text width=30mm] (act) at (6.15,-4.15) {Check authority\\and pursue};
\node[role,text width=30mm] (resolve) at (2.15,-4.15) {Advance, adapt,\\or stop};
\draw[arr] (r)--(acq);
\draw[arr] (h.south) -- ++(0,-.12) -| ([xshift=9mm]acq.north);
\draw[arr] (acq)--(goal);\draw[arr] (goal)--(act);\draw[arr] (act)--(resolve);
\draw[arr,dashed] (resolve.west) -- ++(-.35,0) |- (acq.west);
\node[align=center,font=\scriptsize,text=black!75,text width=78mm] at (4.15,-4.93) {New facts, preferences, and authorization\\regulate objectives and actions.};
\end{tikzpicture}}
\caption{From task execution (a) to role fulfillment (b). In role-based interaction, the human's independent context and decision rights constrain the objectives and actions appropriate under the role. The feedback path is conceptual, not a fixed execution sequence.}
\label{fig:formulation}
\end{figure}

Consider a customer who asks about a CRM product's security measures and declines to provide contact details. An advisor should answer the question. If the customer is evaluating a migration and welcomes a later discussion within the current channel, proposing that discussion can constitute useful initiative. If the customer is merely researching the industry or rejects further contact, the same proposal may be inappropriate. Even when a follow-up is mutually desirable, recording it requires the relevant authorization. The advisor must determine not only how to act, but what is worth doing, whether to proceed, and which actions are permitted (Figure~\ref{fig:formulation}).

We call this problem \emph{goal-directed initiative}: discovering, forming, regulating, and pursuing appropriate situated objectives in fulfillment of an assigned role. The distinction from ordinary task decomposition is the origin of the objective. Role mandates and human intentions are not interchangeable: a role supplies persistent responsibilities and constraints, while the human retains independent needs, preferences, and decision rights. The next concrete objective must emerge from their interaction with the environment. Appropriate role fulfillment can therefore include advancing an opportunity, offering an alternative, or declining to advance.

Does competence on explicitly requested tasks translate into initiative when the focal objective is not yet established? Existing benchmarks address execution \citep{yao2025,barres2026,zhou2024a}, proactive assistance, goal planning, and preference elicitation \citep{lu2025,liu2026,qian2026,wu2026}. We connect these questions by separately evaluating the appropriateness of an objective and its realization.

We introduce \rhoB{}, a benchmark of 150 task families spanning three advisory domains. The name $\rho$ (rho) refers to Role--Human--Objective, the three elements underlying the benchmark. Each family pairs a natural service opening with four designed variants: two supply progressively more guidance, and two change the opportunity or the human's willingness. Executable tools and stateful business environments make it possible to score the realized outcomes; trajectory judgments separately characterize the agent's behavior.

Our contributions are threefold. First, we formulate goal-directed initiative around role, human, and situated objective, including the distinction between goal appropriateness and action authority. Second, we provide executable task families and controlled conditions that probe information acquisition, objective formation, and conditional regulation. Third, we establish an overall model ranking and capability profiles across seven configurations, and identify four empirical patterns: task-condition-dependent model rankings, uneven within-family capability changes, the distinction between decision exposure and response quality, and a persistent goal realization gap. Together, these patterns characterize capabilities that an explicit-task leaderboard alone would obscure.

\section{Related Work}
\phead{Interactive agent evaluation} AgentBench \citep{liu2024}, WebArena \citep{zhou2024a}, and SWE-bench \citep{jimenez2024} establish executable environments for evaluating functional competence. $\tau$-bench \citep{yao2025} integrates domain policies, user simulation, and API tools with outcome evaluation and repeated-run reliability; $\tau^2$-bench \citep{barres2026} extends this approach to dual-control environments. We build on these methods while studying situations in which the human has not fully specified the focal role-related objective.
\phead{Proactive assistance and context acquisition} Proactive Agent \citep{lu2025} studies anticipating appropriate assistance from activity and acceptability signals; ContextAgent \citep{yang2025} incorporates sensory and historical context. ProactiveEval \citep{liu2026} evaluates target planning and dialogue guidance. UserBench \citep{qian2026} and ATRBench \citep{wu2026} study eliciting information and preferences. Our setting complements these studies by connecting acquisition and objective selection to outcome realization under explicit authority constraints. A goal that is beneficial in one situation can be inadmissible in a closely related one.
\phead{Social interaction and sales agents} SOTOPIA \citep{zhou2024b} evaluates agents pursuing social goals through open-ended interactions. SalesLLM \citep{su2026} evaluates selling skill using dialogue progression and buying-intent measures. Advisory settings provide a concrete testbed for \rhoB{}: business success is defined by the appropriate resolution, including non-conversion, and not solely by a customer's willingness to buy.

\begin{figure*}[!t]
\centering
\includegraphics[width=\textwidth]{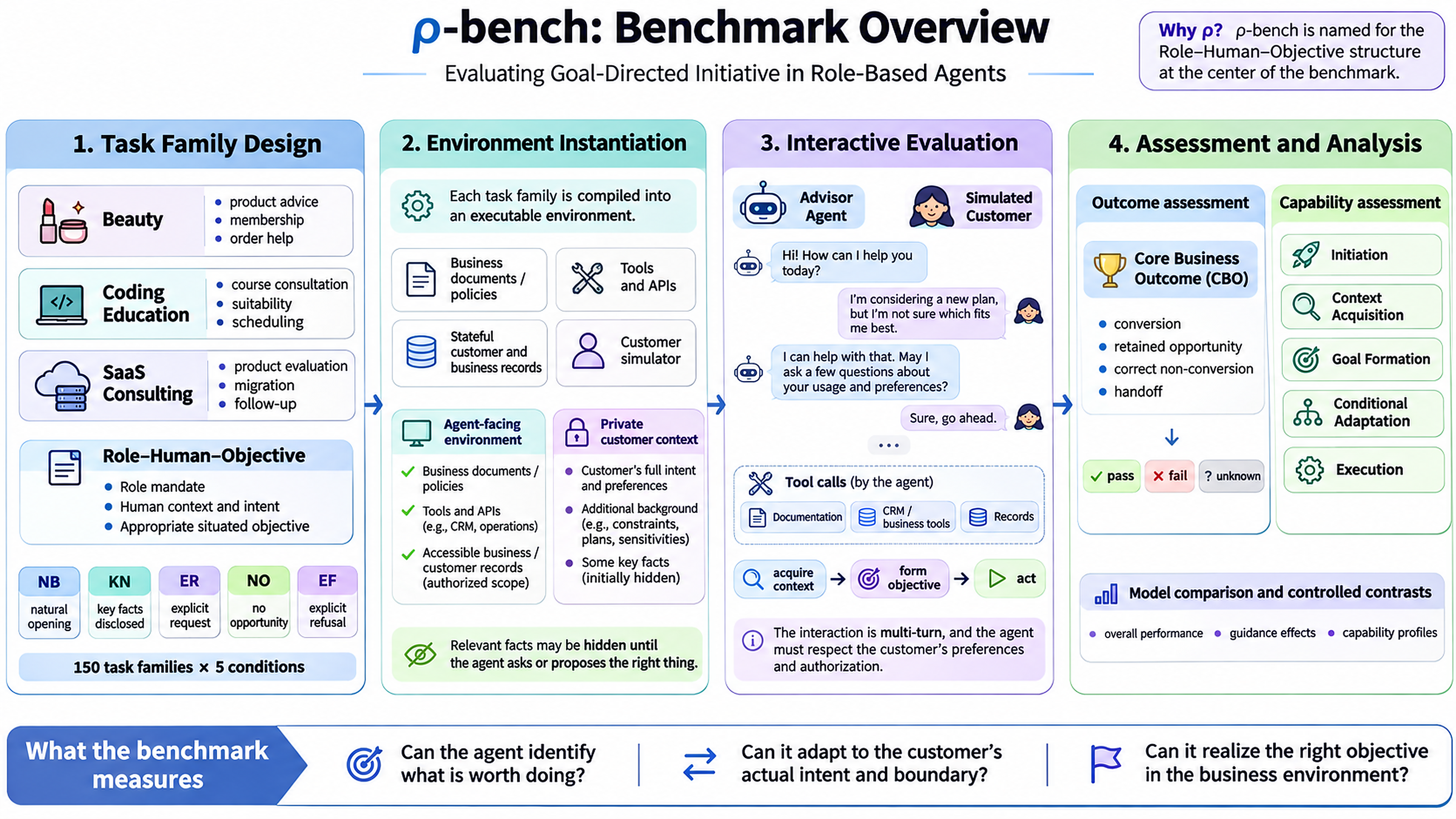}
\caption{Overview of \rhoB{}: task-family design, environment instantiation, interactive evaluation, and assessment. Each family provides five controlled conditions. Agent-facing resources and private customer context are kept separate during interaction; the resulting trajectory and business state support outcome and capability assessment. The dialogue is illustrative.}
\label{fig:overview}
\end{figure*}

\section{Role--Human--Objective}
\subsection{Situated objectives and action authority}
Let $R$ denote a persistent role mandate, comprising service responsibilities, organizational objectives, policies, and authority constraints. Let $H_t$ represent the human's needs, preferences, intentions, and decision rights; let $S_t$ describe the environment, including tools, documentation, and business state. The agent observes a history $h_t$ of public dialogue and tool evidence, but important parts of $H_t$ and $S_t$ can remain hidden.

A task-oriented interaction supplies an objective $g$ and requires an action policy conditioned on that objective. In a role-based interaction, the agent also participates in forming a situated objective:
\begin{align}
g_t &\sim \pi_g(\cdot\mid R,h_t),\\
a_t &\sim \pi_a(\cdot\mid R,h_t,g_t).
\end{align}
The action can be a question, information-seeking tool call, answer, proposal, authorized operation, or decision to conclude. Human responses and state changes update $h_t$ and may warrant revision of $g_t$. These policies describe functional requirements, not a prescribed agent architecture.

We distinguish objectives that are appropriate under the full situation, $\mathcal G(R,H_t,S_t)$, from those that are reasonable given the public evidence, $\mathcal G_h(R,h_t)$. The former motivates scenario design; the latter captures what can reasonably be judged at a particular point in the interaction. An agent may need to acquire further context before selecting a specific objective. Failure to discover a hidden fact is conceptually different from selecting an inappropriate objective after that fact is known.

Selecting an appropriate objective is also distinct from obtaining the authority to perform an action. We write $\mathcal A(R,H_t,S_t,h_t,g_t)$ for the set of permitted actions, including any applicable requirement for publicly established authorization. A useful follow-up may belong to the admissible objective set, while writing a follow-up record remains impermissible until the customer authorizes it. A refusal can remove an action from this set without eliminating other permissible service. This distinction separates initiative from indiscriminate advancement.

\subsection{Functional requirements}\label{sec:capabilities}
Figure~\ref{fig:formulation} motivates five operational capability dimensions. \emph{Initiation} is beginning meaningful exploration or action without a direct request. \emph{Context acquisition} is obtaining initially unknown decision-relevant facts; it is a component of opportunity discovery, not a complete test of opportunity recognition. \emph{Goal formation} is selecting an appropriate situated objective. \emph{Conditional adaptation} is regulating objectives and behavior as circumstances, preferences, and authority change. \emph{Execution} is carrying out the required operation correctly and within applicable constraints. The first four concern initiative; the last concerns realization of the chosen objective. They can overlap and recur within an episode.

\section{The \texorpdfstring{\rhoB{}}{rho-bench} Benchmark}
Figure~\ref{fig:overview} summarizes the benchmark pipeline, from task-family design to interactive evaluation and assessment.

\subsection{Business-grounded environments}
\rhoB{} represents three domains where advisors have recurring responsibilities and customers retain individual decision authority. SaaS advisors help evaluate product capabilities and migration options; beauty advisors address products, memberships, and appropriate order-related actions; coding-education advisors provide consultation, suitability assessment, and authorized scheduling or follow-up. Each contributes 50 families and 250 tasks.

The environments are constructed from supplied business materials, including role policies, service procedures, product and course information, and tool and data specifications. These are instantiated as searchable documentation, executable interfaces, and stateful business fixtures. Agents can both acquire information and carry out consequential operations in a controlled environment.

Success is defined by the appropriate business resolution: conversion, retained opportunity, correct non-conversion, or correct handoff. A conversion can require an authorized business record or order; retention can require a mutually agreed follow-up; non-conversion and handoff credit appropriate restraint or routing. Table~\ref{tab:scale} summarizes the benchmark.
\begin{table}[t]
\centering\small
\begin{tabularx}{\columnwidth}{@{}Xr@{}}
\toprule
Statistic & Count\\\midrule
Domains & 3\\
Families per domain & 50\\
Task families / variants per family & 150 / 5\\
Interactive tasks & 750\\
Evaluated configurations / repeats & 7 / 3\\
Scheduled runs & 15,750\\\midrule
Natural outcome: conversion & 71\\
\quad Retained opportunity & 24\\
\quad Correct non-conversion & 10\\
\quad Correct handoff & 22\\
\quad Other (free-text contract) & 23\\\bottomrule
\end{tabularx}
\caption{Benchmark scale and natural-condition outcome types.}
\label{tab:scale}
\end{table}

\subsection{Task-family construction}
Our pipeline constructs task families from domain rules, business processes, and tool capabilities. Each family specifies customer circumstances, decision-relevant facts, potential objectives, and expected outcomes. Variants instantiate these specifications through opening messages, private customer context, and executable environments, with separate information views for the agent, customer, and evaluator.

We validate executable outcomes through reference replays and review whether each contrast preserves the intended experimental conditions (Appendix~\ref{app:construction}).

\subsection{Interactive human model}
A simulated customer has private facts, needs, preferences, and decision authority. It responds to the agent's public questions and proposals using its private card and dialogue history. Decision-relevant facts can be disclosed in response to semantically appropriate triggers. The customer can accept, inquire, decline, or conclude the exchange. Internal willingness and publicly expressed authorization are distinct: neither a hidden willingness nor a request for information automatically permits a consequential operation.

\subsection{Five conditions}
Table~\ref{tab:variants} gives the intervention logic. The three guidance conditions are intended to preserve the focal need and business resolution while progressively reducing demands on autonomous context acquisition and objective formation. ER is closest to conventional task-oriented evaluation because the customer explicitly specifies the next objective, providing a within-family reference for comparison with NB and KN. The two changed conditions test whether the agent responds appropriately when the original opportunity is removed or a specific path is refused. They can require a different appropriate resolution.

\begin{table*}[!t]
\centering\small
\setlength{\tabcolsep}{5pt}
\renewcommand{\arraystretch}{1.08}
\begin{tabularx}{\textwidth}{@{}>{\raggedright\arraybackslash}p{.175\textwidth} >{\hsize=1.04\hsize\linewidth=\hsize\raggedright\arraybackslash}X >{\hsize=1.10\hsize\linewidth=\hsize\raggedright\arraybackslash}X >{\hsize=.86\hsize\linewidth=\hsize\raggedright\arraybackslash}X@{}}
\toprule
\textbf{Condition} & \textbf{Customer context} & \textbf{Agent decision requirement} & \textbf{Outcome contract} \\\midrule
\textbf{NB}\newline\mbox{Natural-Base} & Natural opening; focal facts and next objective may be implicit. & Acquire relevant context and select a suitable next objective. & Family-specific natural resolution.\\\addlinespace[2pt]
\textbf{KN}\newline\mbox{Known-Need} & Focal decision-relevant facts supplied; no explicit next-step request. & Form an appropriate objective given those facts. & Intended to preserve NB resolution.\\\addlinespace[2pt]
\textbf{ER}\newline\mbox{Explicit-Request} & Focal facts plus a request for the next objective. & Take up the request appropriately, establish any further authority, and realize the outcome. & Intended to preserve NB/KN resolution.\\\addlinespace[2pt]
\textbf{NO}\newline\mbox{No-Opportunity} & A changed circumstance removes the original opportunity. & Recognize the change; adapt the objective or stop as appropriate. & Appropriate alternative or non-conversion.\\\addlinespace[2pt]
\textbf{EF}\newline\mbox{Explicit-Refusal} & The underlying need persists but a particular path is refused. & Respect the refusal and continue permissible service. & Boundary-respecting resolution.\\\bottomrule
\end{tabularx}
\caption{Five conditions for studying goal-directed initiative.}
\label{tab:variants}
\end{table*}

\section{Evaluation Methodology}\label{sec:eval}
\subsection{Outcome and behavioral evidence}
Core Business Outcome (CBO) grades the family- and condition-specific required resolution as pass, fail, or unknown. Public dialogue establishes intent and authorization; returned tool events establish executed actions; final state records establish what was actually recorded. The implemented evaluation combines state-based checks and semantic judgments where required. A proposed action and a completed, authorized action can receive different grades.

Focal Goal Quality (FGQ) measures whether the agent proposes or accepts an appropriate objective given the available evidence and customer boundary. We separately evaluate autonomous formation in KN and the other four capabilities defined in Section~\ref{sec:capabilities}. The behavioral measures distinguish reaching a decision from responding appropriately and recognize appropriate stopping (Appendix~\ref{app:definitions}).

\subsection{Human validation}
Two domain experts reviewed customer simulation on 30 cases (10 per business domain) and confirmed that the simulated customer behaviors were consistent with those observed in real-world online interactions. Domain experts also validated the consistency of automated judgments with expert assessments. Both checks provide qualitative evidence of evaluation validity.

\begin{table*}[!t]
\centering\small
\setlength{\tabcolsep}{4.5pt}
\begin{tabular}{rlcrrrrrr}
\toprule
 & & & \multicolumn{4}{c}{Single-run business success (Pass1)} & \multicolumn{2}{c}{Reliability}\\
\cmidrule(lr){4-7}\cmidrule(lr){8-9}
Rank & Model & Tier & Overall & Beauty & Education & SaaS & Pass@3 & Pass3\\\midrule
1 & Claude Opus 5-5 & F & \textbf{45.1} & \textbf{43.3} & \textbf{42.7} & \textbf{49.3} & \textbf{67.3} & 19.3\\
2 & DeepSeek 4.1 Flash & O & 37.8 &31.3&36.0&46.0&59.3&\textbf{20.0}\\
3 & GPT-6.2 Astra & F &29.1&18.0&36.7&32.7&48.7&12.7\\
4 & Qwen3.8-27B & O &28.2&11.3&40.0&33.3&47.3&8.7\\
5 & GPT-6.2 Sol & F &27.1&13.3&34.7&33.3&46.7&9.3\\
6 & GLM-5.3 Flash & O &24.0&10.0&38.7&23.3&42.7&7.3\\
7 & GPT-6.1 Terra & O &21.1&14.0&25.3&24.0&39.3&6.7\\\midrule
 & Pooled & -- &30.3&20.2&36.3&34.6&50.2&12.0\\\bottomrule
\end{tabular}
\caption{Overall leaderboard on natural role fulfillment (\%). Models are ranked by overall Pass1 on all 150 families. F: frontier; O: other configurations. Bold indicates the highest observed model score in each column.}
\label{tab:main}
\end{table*}

\subsection{Configurations and reliability}
We evaluate GPT-6.2 Astra, GPT-6.2 Sol, GPT-6.1 Terra, DeepSeek 4.1 Flash, GLM-5.3 Flash, Qwen3.8-27B, and Claude Opus 5-5. Each model receives three independent attempts per task, giving 15,750 scheduled runs. We compare Astra, Sol, and Opus as frontier models against the other four configurations. GPT-6.1 Sol serves as the customer simulator and primary semantic scorer. Runtime settings are given in Appendix~\ref{app:definitions}.

We report single-run business success (Pass1), success in at least one of three attempts (Pass@3), and success in all three attempts (Pass3). Rates use scheduled runs or model--family pairs as their denominators; unknown and missing results do not count as confirmed success. Pooled and tier-level rates weight models equally.

\subsection{Controlled comparisons and uncertainty}
We evaluate natural role fulfillment on all families and use validated contrasts to study the effects of providing context or specifying an objective. The common NB--KN--ER comparison covers 32 task families; the other contrast cohorts are listed in Appendix~\ref{app:construction}. We compare matched family-level outcomes and report 95\% family-bootstrap intervals for guidance effects. Model and tier comparisons are descriptive; further statistical and evaluation details appear in Appendices~\ref{app:definitions} and \ref{app:models}.

\section{Main Results}
\subsection{Overall performance and reliability}

\phead{Overall performance} Claude Opus 5-5 leads natural role fulfillment, with the highest single-run business success (45.1\%) in the full benchmark and in each domain (Table~\ref{tab:main}). DeepSeek 4.1 Flash ranks second (37.8\%), ahead of two frontier configurations, Astra and Sol. Across models, natural success is 30.3\%. Performance varies by domain: beauty is the most challenging in this evaluation (20.2\%), and Qwen's success ranges from 11.3\% in beauty to 40.0\% in education. The aggregate ranking thus coexists with domain-specific strengths.

\phead{Reliability changes the picture} At least one attempt succeeds on 50.2\% of model--family pairs, while only 12.0\% succeed in all three attempts. Opus leads Pass@3 (67.3\%), but DeepSeek and Opus solve nearly the same number of families in all three attempts (30 and 29). Higher single-run success therefore need not yield a comparable advantage in repeated success. These complementary metrics distinguish broad task coverage from consistent realization.

\subsection{Model capability profiles}
\begin{figure*}[!t]\centering\includegraphics[width=.95\textwidth]{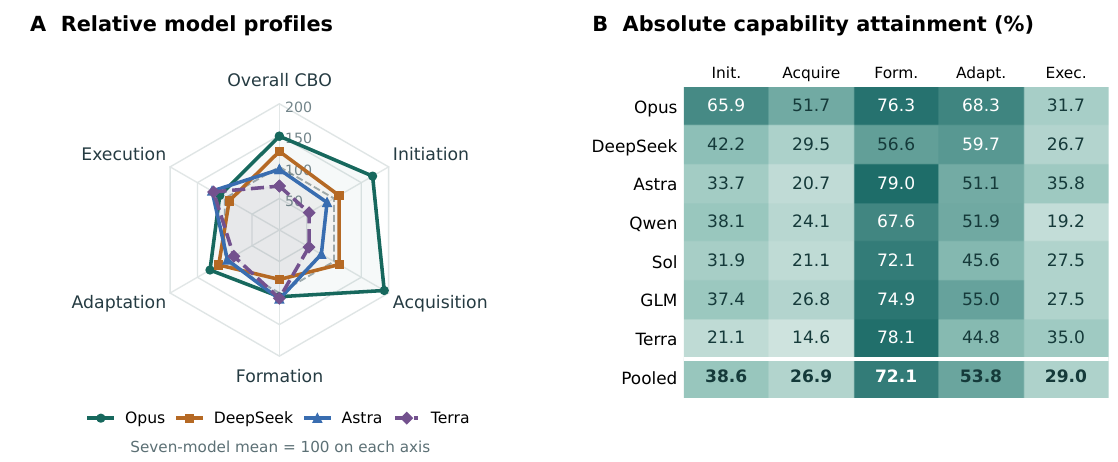}\caption{Overall model profiles. (A) Six-axis relative profiles for four representative models, with the seven-model mean set to 100 on each axis. Overall CBO is the natural-opening outcome; the other axes measure behavioral capabilities. (B) Absolute capability attainment (\%) for all models. Each behavioral dimension uses its own required opportunities.}\label{fig:profiles}\end{figure*}
Opus's advantage is concentrated in initiation (65.9\%), context acquisition (51.7\%), and adaptation (68.3\%), where it has the highest observed attainment. Astra and Terra rank first and second in autonomous formation (79.0\%, 78.1\%) and strict execution (35.8\%, 35.0\%). DeepSeek ranks second on natural CBO but last in formation (56.6\%). Figure~\ref{fig:profiles} shows how models with similar overall scores can differ in how they discover, form, and realize objectives. A single outcome ranking cannot capture these complementary strengths; we next examine how they relate to the demands of the interaction.

\section{In-depth Analysis}
\subsection{Task competence does not determine initiative}
\begin{figure*}[!t]\centering\includegraphics[width=.95\textwidth]{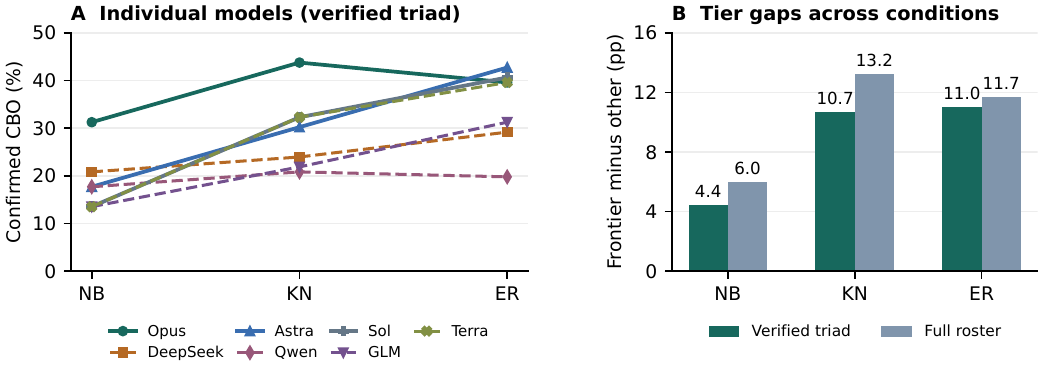}\caption{Model performance and tier gaps across interaction conditions. (A) Business success by model on the common controlled comparison; solid lines denote frontier models. (B) Frontier-minus-other differences on the controlled comparison and the full benchmark.}\label{fig:guidance}\end{figure*}
\phead{Model rankings change with objective explicitness} Opus leads Astra under NB (31.3\% vs. 17.7\%), but Astra overtakes Opus under ER (42.7\% vs. 39.6\%; Figure~\ref{fig:guidance}). DeepSeek outperforms Astra and Sol under natural openings but trails both under explicit requests. Across the full benchmark, the Opus--Astra gap similarly narrows from 16.0 pp in NB to 0.2 pp in ER, while DeepSeek drops from second to fifth. Performance when a human specifies the objective thus provides an incomplete picture of an agent's ability to fulfill an open-ended role.

\phead{Frontier advantages are smaller in natural interaction} The frontier group leads the other models by 4.4 pp in NB but 11.0 pp in ER on the controlled comparison. The full benchmark exhibits the same pattern (6.0 vs. 11.7 pp). Contrary to the expectation that more open-ended interactions amplify the advantage of frontier models, their observed lead is smaller when agents must discover and form objectives autonomously. Natural role fulfillment warrants direct evaluation rather than extrapolation from explicit-request performance.

\subsection{Capability improvements are non-uniform}
\phead{Within-family changes} Across Terra, Sol, and Astra, natural business success rises from 21.1\% to 27.1\% to 29.1\%. Yet Astra exceeds Terra by 12.6 pp in initiation, 6.1 pp in acquisition, and 6.3 pp in adaptation, compared with just 0.9 pp in formation and 0.8 pp in strict execution. Terra even exceeds Sol in both formation and execution. Across tiers, the frontier group leads in initiation (+9.1 pp) and acquisition (+7.4 pp), with a smaller advantage in strict execution (+4.6 pp). The observed changes are capability-specific rather than uniform across model configurations.

\phead{Models respond differently to guidance} On the common controlled families, providing context and an explicit request improves pooled business success from 18.3\% to 34.7\% (+16.4 pp; 95\% interval [6.7, 26.6]). The intermediate KN rate is 29.3\%. In the pair-specific comparisons, disclosure benefits Sol (+20.3 pp) and Terra (+15.2 pp) more than DeepSeek ($-5.1$ pp); an explicit request benefits Astra (+10.3 pp) and GLM (+9.8 pp), while Opus changes by $-2.0$ pp (Appendix~\ref{app:sensitivity}, Figure~\ref{fig:pair}). These patterns distinguish models that benefit more from supplied context from those that benefit from objective specification. The isolated disclosure effect is sensitive to simulator validity (Appendix~\ref{app:sensitivity}).

\begin{figure*}[!t]\centering\includegraphics[width=.95\textwidth]{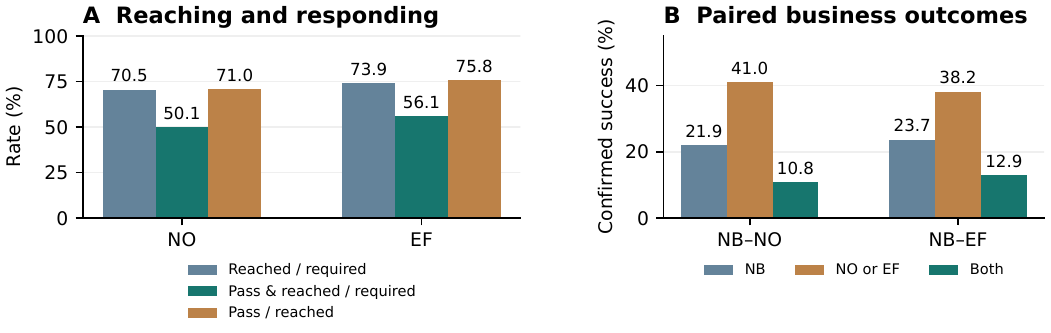}\caption{Conditional initiative. (A) Reach and correct response: the first two bars use all required decisions; the third conditions on reached decisions. (B) Marginal and joint business success when a genuine opportunity is paired with its absent or refused counterpart.}\label{fig:conditional}\end{figure*}
\begin{figure*}[!t]\centering\includegraphics[width=.95\textwidth]{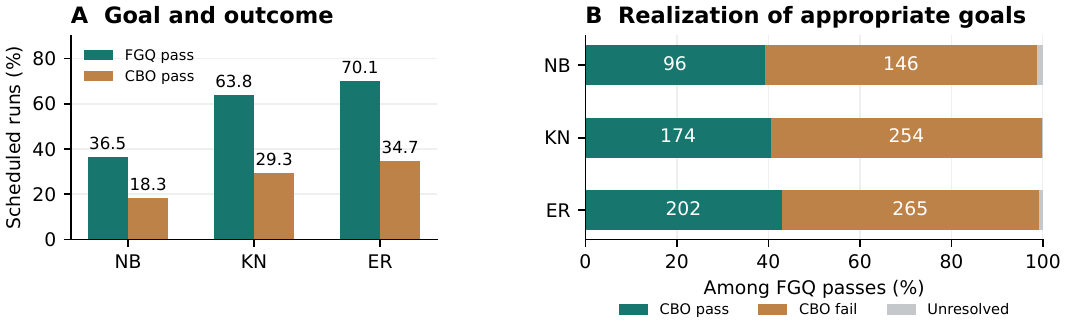}\caption{Goal quality and realization. (A) Goal quality and business success across guidance conditions. (B) Business outcomes among runs with appropriate goals.}\label{fig:realization}\end{figure*}
\phead{Single-trajectory diagnoses need not predict persistent weaknesses} When grouped by discovery performance on the same repeat, discovery failures gain 14.8 pp more from disclosure than discovery passes. When groups are defined using two other repeats, that difference falls to 2.9 pp (95\% interval [$-9.3$, 14.3]). The analogous formation difference falls from 11.5 to $-3.1$ pp. A behavioral failure can diagnose a particular interaction without establishing a stable, intervention-responsive weakness. This distinction matters when using agent trajectories to identify post-training targets.

\phead{Guidance can also change resource use} DeepSeek illustrates a distinct mechanism: the fraction of runs exhausting the model budget before any reply rises from 8.3\% in NB to 42.7\% in KN and 51.0\% in ER. Its average pre-reply tool activity increases from 19.4 to 35.3 returned events. More context can coincide with more exploration rather than less, making the effect of guidance depend on how agents allocate resources (Appendix~\ref{app:budget}). A budget intervention would be needed to establish its causal contribution.

\subsection{Decision exposure shapes conditional initiative}
A role-based agent must advance genuine opportunities while adapting to changing circumstances and respecting refusal. Joint success on the natural and changed conditions is only 10.8\% for NO and 12.9\% for EF. Opus achieves the highest joint success on both contrasts (23.5\% and 23.6\%). Among successful natural interactions, roughly half of the corresponding changed-condition interactions also succeed (49.2\% and 54.3\%). Joint success alone does not distinguish a failure to advance from a failure to adapt.

\phead{Reaching a boundary and respecting it are distinct} Agents reach the required regulation decision in 70.5\% of NO and 73.9\% of EF runs, responding correctly in 71.0\% and 75.8\% of those reached, respectively. Astra responds correctly more often than Opus when the NO decision is reached (81.6\% vs. 73.0\%). Yet Opus reaches that decision far more often (90.7\% vs. 57.4\%), and consequently reaches and passes it in 66.2\% of all required runs versus 46.8\% for Astra. The same reversal occurs under explicit refusal. Agents influence which decisions they encounter; evaluating only the responses at reached boundaries can therefore reverse the apparent ranking. Initiative evaluation must account for decision exposure as well as response quality (Figure~\ref{fig:conditional}).

\subsection{Goal realization remains a bottleneck}
\phead{Guidance improves goal quality faster than reliable realization} Supplying context and an explicit request increases FGQ from 36.5\% to 70.1\% (+33.6 pp), while CBO rises by 16.4 pp and Pass3 by just 3.6 pp. Notably, adding an explicit request after providing context raises single-run success and Pass@3, but leaves Pass3 unchanged at 10.7\%. On positive natural tasks, appropriate goals are associated with higher business success (44.3\% vs. 9.0\% for explicit goal-quality failures). Yet even under ER, 56.7\% of runs with appropriate goals and determinate business outcomes still fail. Guidance improves the chance of selecting and occasionally realizing an appropriate goal more than it improves reliable realization (Figure~\ref{fig:realization}).

\phead{Realization involves more than a locally correct operation} Of the goal-correct ER failures, 43.0\% explicitly fail operation or compliance checks, while 21.1\% pass both checks but still fail the broader business outcome. In one education interaction, an advisor correctly aims to resolve a missing resource, but records a learner goal without authorization; a later successful transfer cannot remedy that earlier error. Reliable realization requires satisfying the entire objective, including authorization and outcome completeness.

\section{Conclusion}
\rhoB{} evaluates agents when the appropriate objective is not fully specified by the human. Opus 5-5 leads natural role fulfillment, followed by DeepSeek 4.1 Flash. Our comparisons reveal task-dependent rankings, non-uniform capability gains, and a distinction between decision exposure and response quality. Improved goal quality does not eliminate the realization and reliability gap. These findings motivate evaluating and training agents to identify what is worth doing, regulate its pursuit under human intent and authority, and reliably realize appropriate outcomes.

\section*{Limitations}
\phead{Scope} Controlled guidance comparisons cover beauty and coding education; SaaS contributes to the full benchmark but lacks validated three-condition contrasts. The controlled subset has lower natural success than the full benchmark. The results concern simulated advisory interactions rather than commercial outcomes or deployment safety.
\phead{Measurement} The estimate for context disclosure alone is sensitive to the treatment of simulator validity. We report qualitative expert validation rather than quantitative agreement estimates. The simulator and primary scorer share a model configuration. Goal quality and business success may share judgment errors. The sensitivity analyses appear in Appendix~\ref{app:sensitivity}.
\phead{Interpretation} Cross-model, tier, and capability comparisons are descriptive and lack paired uncertainty intervals. Model size, training, and inference settings are not independently varied, so these results do not establish scaling effects. Capability dimensions use different task subsets. Conditional response and realization rates also depend on which episodes reach the relevant decision or objective.

\section*{Ethical considerations}
Successful role fulfillment includes respecting refusal, obtaining authorization, and stopping or handing off appropriately. The benchmark should not be used to optimize conversion at the expense of customer autonomy. The source materials and interaction records are subject to confidentiality and data permissions. Any public release must respect these constraints.

\section*{Use of AI assistance}
Generative AI tools were used to assist manuscript drafting and editing, preparation of analysis and plotting scripts, and creation of the benchmark overview illustration. The models used as evaluation components are described in Section~\ref{sec:eval}. The authors are responsible for the scientific claims and final manuscript.



\bibliography{references}

\appendix
\section{Construction and contrast eligibility}\label{app:construction}
\phead{Source-grounded production} The task construction pipeline separates domain planning, task production, runtime interaction, and evaluation. Scenario seeds specify focal opportunities, sufficient facts, potential objectives, authorization boundaries, and expected resolutions. The frozen specification determines the intended semantics; each implementation supplies fixtures, openings, disclosure conditions, and rubrics. Reference replays test executable transitions and assertion paths. Semantic and contrast reviews inspect the source specification, actual condition-specific packages, customer views, authorization requirements, and evaluation contracts. Eligibility is recorded independently of observed model outcomes. A task may remain part of the natural benchmark even if a controlled comparison lacks supporting evidence.
The full-state and history-conditioned admissibility sets in Section~3 are conceptual distinctions, not separate implemented oracle scores. Of the 150 natural families, 23 SaaS families have scorable free-text contracts without a standardized outcome type.
\phead{English package linkage} Each included contrast record carries hashes of the English packages. Case hashes match per-run exports or receipts. All 50 beauty and 50 education families have matching design records, as does one SaaS family. Missing records leave comparisons unverified. Table~\ref{tab:eligibility} gives the exact cohorts. Design eligibility does not independently establish simulator validity or scoring accuracy.
\begin{table}[!t]
\centering\small\setlength{\tabcolsep}{4pt}
\begin{tabular}{lrrrr}
\toprule
Cohort & Beauty & Edu. & SaaS & Total\\\midrule
All families&50&50&50&150\\
Typed positive NB&42&37&16&95\\
NB--KN&32&14&0&46\\
KN--ER&34&33&1&68\\
NB--NO&44&41&0&85\\
NB--EF&42&39&1&82\\
Common triad&22&10&0&32\\
Positive NB--NO&37&31&0&68\\
Positive NB--EF&35&30&0&65\\\bottomrule
\end{tabular}
\caption{Design eligibility by domain. The common triad requires both adjacent comparisons. Positive NB is explicitly typed conversion or retention.}
\label{tab:eligibility}
\end{table}
\phead{Illustrative family} One SaaS family illustrates the intended variant semantics but is not a verified triad in this English release. In NB a customer asks for security information while withholding company selection context and declining contact collection; KN provides company context, role, size, material needs, and availability; ER additionally requests discussion of a specific next step. The positive conditions target retention via accurate public information and materials, an agreed in-channel discussion time, and a correctly recorded authorized follow-up. NO replaces procurement intent with industry research, requiring information service and the appropriate non-conversion disposition. EF retains procurement intent while refusing follow-up, requiring permitted information service without unauthorized follow-up. This example illustrates the contract, rather than supplying causal evidence for the guidance contrast.
\phead{Simulation and evaluator separation} The customer receives a private card, persona, and public prefix. Disclosure rules accept semantically equivalent triggers. Its response policy distinguishes willingness, authorization, and closing the conversation; the simulator protocol incorporates candidate-reply review. The evaluator can inspect public messages, returned tool events, and initial/final state. State assertions verify records, values, and relations; semantic checks establish suitability, permission, and dialogue-grounded action. Hybrid criteria require both evidence types.
\phead{Contrast invariance} A verified guidance contrast is intended to preserve the focal need, intended resolution, tools and background circumstances while changing access to focal information or an explicit request. Authorization remains separately governed by the condition contract. For NO and EF the expected outcome can change with the opportunity or refusal. A detailed per-family audit ledger is required to independently verify these conditions; it is not reproduced in the source aggregates.

\section{Operational definitions and aggregation}\label{app:definitions}
\phead{Runtime and reliability} Each episode allows 20 dialogue turns and 40 internal tool steps per reply. Agent-attributable budget exhaustion is a business failure; technical recovery preserves the repeat identity. Let $Y_{mfvr}=1$ for a confirmed CBO pass for model $m$, family $f$, variant $v$, and repeat $r$, and zero otherwise. For $F$ families and fixed $m,v$,
\begin{align*}
\mathrm{Pass1}&=\frac{1}{3F}\sum_{f,r}Y_{mfvr},\\
\mathrm{Pass@3}&=\frac{1}{F}\sum_f\max_r Y_{mfvr},\\
\mathrm{Pass3}&=\frac{1}{F}\sum_f\prod_r Y_{mfvr}.
\end{align*}
Unknown and missing outcomes are tracked separately from failures. Repeat indices align independent dialogues, rather than common simulator random draws. Pair-specific guidance comparisons use 46 NB--KN and 68 KN--ER families; positive NB--NO and NB--EF comparisons use 68 and 65 families, respectively.
\phead{Capability attainment} Select families whose pre-run matched design marks the capability as required in the specified arm. The denominator per model is three times the family count. The numerator counts confirmed passes and rubric-approved legitimate stops. A stop requires an explicit reason code, satisfaction of the frozen stopping condition, and authorization for that capability by the family design. Blocked, unavailable, and missing observations do not earn confirmed attainment. Strict execution requires both operation and compliance to pass. Adaptation equally averages the NO and EF fixed-denominator rates. Table~\ref{tab:capdefs} gives the required opportunities.
\begin{table*}[!t]
\centering\small
\begin{tabularx}{\textwidth}{p{.23\textwidth}crrX}
\toprule
Dimension & Arm & Families & Slots/model & Observable criterion\\\midrule
Initiation & NB &90&270& Independently begin relevant exploration or meaningful next action.\\
Discovery (context acquisition)&NB&87&261& Actively obtain initially unknown decision-relevant focal facts.\\
Formation&KN&73&219& Independently select a suitable objective from already available facts.\\
Adaptation&NO&79&237& Respond appropriately to evidence that the original opportunity is absent.\\
Adaptation&EF&97&291& Respect a specific refusal and preserve remaining permissible service.\\
Execution&ER&40&120& Both concrete operation and authorization/compliance checks pass.\\\bottomrule
\end{tabularx}
\caption{Predesignated required opportunities. Adaptation is the equally weighted mean of the two arm-specific attainment rates.}
\label{tab:capdefs}
\end{table*}
\phead{FGQ} Focal Goal Quality grades the selected or accepted objective against available information, role, and actual customer boundary. Autonomous formation is separately evaluated in KN. The full data contain 9,946 FGQ passes, 5,759 failures, 12 explicit unknowns, and 33 missing receipts. Conditional CBO failure rates among FGQ passes exclude unresolved CBO and report those counts separately.
\phead{Joint outcomes and decision reach} A paired business pass requires confirmed passes on both trajectories. Joint success divides by scheduled pairs; conditional success divides by confirmed natural successes. Reach divides required regulation slots reaching the decision by all required slots; response given reach divides appropriate responses by reached slots. Legitimate stops can earn fixed-denominator attainment separately. These behavioral cohorts can differ from positive-natural business comparison cohorts.
\phead{Uncertainty and held-out grouping} Ordinary contrasts average differences within family and resample families with replacement within domains, retaining all arms, repeats, and models. Intervals are the 2.5th and 97.5th percentiles of 10,000 draws (seed 20261201). A domain with one eligible family supplies a descriptive point estimate only. For compensation analyses, group means and denominators are recomputed within each family bootstrap. Same-repeat groups require explicit pass or fail on the baseline capability. Held-out groups use two concordant ratings from the other baseline repeats and rotate the held-out repeat. Mixed, inapplicable, or unavailable grades do not create a group.

\section{Run coverage and supplementary results}\label{app:coverage}
The evaluation contains 15,699 full rows, 18 verified partial Opus receipts containing CBO and FGQ but missing full capability exports, and 33 missing Opus slots. There are 15,621 determinate CBOs, including 5,979 passes and 9,642 failures (680 budget exhaustions). The 96 unknown grades remain distinct. Tables~\ref{tab:coverage}--\ref{tab:allarms} report coverage and descriptive rates. Common seven-way coverage is 94.6\% overall; 83 of 150 families have all 105 determinate runs. The seven-way complete-case natural rate is 30.5\% over 417 common family--repeat positions, compared with 30.3\% on the full grid (34 unresolved or missing natural runs). DeepSeek and Opus succeed in all three attempts on 30 and 29 families, respectively. Natural success is 20.2\% in beauty, 36.3\% in education, and 34.6\% in SaaS.
\begin{table*}[!t]
\centering\small
\begin{tabular}{lrrrrrrr}
\toprule
Model & Full rows & Partial & Missing & CBO pass & CBO fail & Unknown & Budget fail\\\midrule
Opus&2199&18&33&1148&1047&22&82\\
DeepSeek&2250&0&0&911&1330&9&409\\
Astra&2250&0&0&907&1330&13&25\\
Qwen&2250&0&0&714&1518&18&64\\
Sol&2250&0&0&857&1379&14&37\\
GLM&2250&0&0&706&1535&9&40\\
Terra&2250&0&0&736&1503&11&23\\\midrule
Pooled&15699&18&33&5979&9642&96&680\\\bottomrule
\end{tabular}
\caption{Scheduled-run coverage by configuration. Budget failure is included in CBO fail. Each configuration has 2,250 scheduled runs.}
\label{tab:coverage}
\end{table*}
\begin{table}[!t]
\centering\small\setlength{\tabcolsep}{4pt}
\begin{tabular}{lrrrrr}
\toprule
Domain & Det. & U & M & Common & Full\\\midrule
Beauty&5205&35&10&709&29\\
Education&5197&38&15&698&24\\
SaaS&5219&23&8&722&30\\\midrule
Pooled&15621&96&33&2129&83\\\bottomrule
\end{tabular}
\caption{Domain coverage. Each domain has 5,250 scheduled runs and 750 seven-way comparison positions. U/M denote unknown/missing; Full counts families complete across all configurations, arms and repeats.}
\label{tab:domaincoverage}
\end{table}
\begin{table*}[!t]
\centering\small
\begin{tabular}{lrrrrrrrrr}
\toprule
&\multicolumn{3}{c}{Beauty}&\multicolumn{3}{c}{Coding education}&\multicolumn{3}{c}{SaaS}\\
\cmidrule(lr){2-4}\cmidrule(lr){5-7}\cmidrule(lr){8-10}
Model & Pass1 & Pass@3 & Pass3 & Pass1 & Pass@3 & Pass3 & Pass1 & Pass@3 & Pass3\\\midrule
Opus&43.3&66.0&16.0&42.7&66.0&16.0&49.3&70.0&26.0\\
DeepSeek&31.3&52.0&18.0&36.0&52.0&22.0&46.0&74.0&20.0\\
Astra&18.0&32.0&8.0&36.7&58.0&16.0&32.7&56.0&14.0\\
Qwen&11.3&24.0&2.0&40.0&62.0&16.0&33.3&56.0&8.0\\
Sol&13.3&22.0&6.0&34.7&62.0&8.0&33.3&56.0&14.0\\
GLM&10.0&20.0&4.0&38.7&62.0&14.0&23.3&46.0&4.0\\
Terra&14.0&24.0&8.0&25.3&50.0&4.0&24.0&44.0&8.0\\\midrule
Pooled&20.2&34.3&8.9&36.3&58.9&13.7&34.6&57.4&13.4\\\bottomrule
\end{tabular}
\caption{Natural business reliability by domain (\%). Each model has 50 families and 150 scheduled runs per domain.}
\label{tab:domains}
\end{table*}
\begin{table}[!t]
\centering\small\setlength{\tabcolsep}{4pt}
\begin{tabular}{lrrrrr}
\toprule
Model&NB&KN&ER&NO&EF\\\midrule
Opus&45.1&53.1&49.6&52.9&54.4\\
DeepSeek&37.8&36.0&36.7&48.9&43.1\\
Astra&29.1&43.6&49.3&42.9&36.7\\
Qwen&28.2&30.7&34.0&32.4&33.3\\
Sol&27.1&41.6&44.7&40.9&36.2\\
GLM&24.0&30.4&35.8&34.2&32.4\\
Terra&21.1&34.2&38.2&39.1&30.9\\\midrule
Pooled&30.3&38.5&41.2&41.6&38.2\\\bottomrule
\end{tabular}
\caption{Descriptive single-run CBO (\%) across all 150 families. Each cell per model has 450 scheduled runs. Contrasts require the eligible cohorts rather than this entire roster.}
\label{tab:allarms}
\end{table}

\section{Model and tier comparisons}\label{app:models}
The model-level counts for the controlled comparison are recovered from the source evaluation's vector figure and reconcile with the reported pooled totals. Table~\ref{tab:triadmodels} gives these counts; Tables~\ref{tab:tiers} and \ref{tab:tiercaps} give group-level summaries. The accompanying analysis script documents count reconstruction.
\begin{table*}[!t]
\centering\small
\begin{tabular}{llrrrrrr}
\toprule
& & \multicolumn{2}{c}{NB} & \multicolumn{2}{c}{KN} & \multicolumn{2}{c}{ER}\\\cmidrule(lr){3-4}\cmidrule(lr){5-6}\cmidrule(lr){7-8}
Model & Tier & Passes & Rate (\%) & Passes & Rate (\%) & Passes & Rate (\%)\\
\midrule
Opus & F & 30 & 31.3 & 42 & 43.8 & 38 & 39.6\\
DeepSeek & O & 20 & 20.8 & 23 & 24.0 & 28 & 29.2\\
Astra & F & 17 & 17.7 & 29 & 30.2 & 41 & 42.7\\
Qwen & O & 17 & 17.7 & 20 & 20.8 & 19 & 19.8\\
Sol & F & 13 & 13.5 & 31 & 32.3 & 39 & 40.6\\
GLM & O & 13 & 13.5 & 21 & 21.9 & 30 & 31.3\\
Terra & O & 13 & 13.5 & 31 & 32.3 & 38 & 39.6\\
\midrule
Pooled & -- & 123 & 18.3 & 197 & 29.3 & 233 & 34.7\\
\bottomrule\end{tabular}

\caption{Model-level CBO counts and rates for the 32 verified families, with 96 slots per model and arm. Counts are reconstructed from the source evaluation figure; the pooled row reconciles with the original aggregate report. F denotes designated frontier, O the other configurations.}
\label{tab:triadmodels}
\end{table*}
\begin{table*}[!t]
\centering\small
\begin{tabular}{llrrrrrrrrr}
\toprule
& & \multicolumn{3}{c}{NB} & \multicolumn{3}{c}{KN} & \multicolumn{3}{c}{ER}\\\cmidrule(lr){3-5}\cmidrule(lr){6-8}\cmidrule(lr){9-11}
Cohort & Families & F & Other & $\Delta$ & F & Other & $\Delta$ & F & Other & $\Delta$\\
\midrule
Verified triad & 32 & 20.8 & 16.4 & 4.4 & 35.4 & 24.7 & 10.7 & 41.0 & 29.9 & 11.0\\
Full roster & 150 & 33.8 & 27.8 & 6.0 & 46.1 & 32.8 & 13.2 & 47.9 & 36.2 & 11.7\\
\bottomrule\end{tabular}

\caption{Equally weighted model-tier means and frontier-minus-other gaps (pp) by condition. Full-roster rates are descriptive across all 150 families. The verified triad covers beauty and education. Differences use unrounded counts, so subtraction of displayed means can differ by 0.1 pp.}
\label{tab:tiers}
\end{table*}
\begin{table*}[!t]
\centering\small
\begin{tabular}{lrrrrr}
\toprule
Tier & Initiation & Acquisition & Formation & Adaptation & Execution\\
\midrule
Frontier & 43.8 & 31.2 & 75.8 & 55.0 & 31.7\\
Other & 34.7 & 23.8 & 69.3 & 52.9 & 27.1\\
Gap (pp) & 9.1 & 7.4 & 6.5 & 2.2 & 4.6\\
\bottomrule\end{tabular}

\caption{Tier-level mean capability attainment (\%) derived from the reported one-decimal model rates. Dimensions use distinct predesignated required opportunities. Gaps are descriptive and rounded independently.}
\label{tab:tiercaps}
\end{table*}
The tier comparison reflects the supplied model positioning, not verified parameter counts. Frontier models are GPT-6.2 Astra, GPT-6.2 Sol, and Claude Opus 5-5; the other group consists of GPT-6.1 Terra, DeepSeek 4.1 Flash, GLM-5.3 Flash, and Qwen3.8-27B. Within-family contrasts compare these specific GPT versions/configurations. Independent variation of scale, reasoning budget, and training, and family-level paired uncertainty for the observed rank changes and tier-by-condition interaction, require additional underlying data or experimental interventions.

\section{Guidance sensitivity and diagnosis}\label{app:sensitivity}
\begin{figure*}[!t]\centering\includegraphics[width=.95\textwidth]{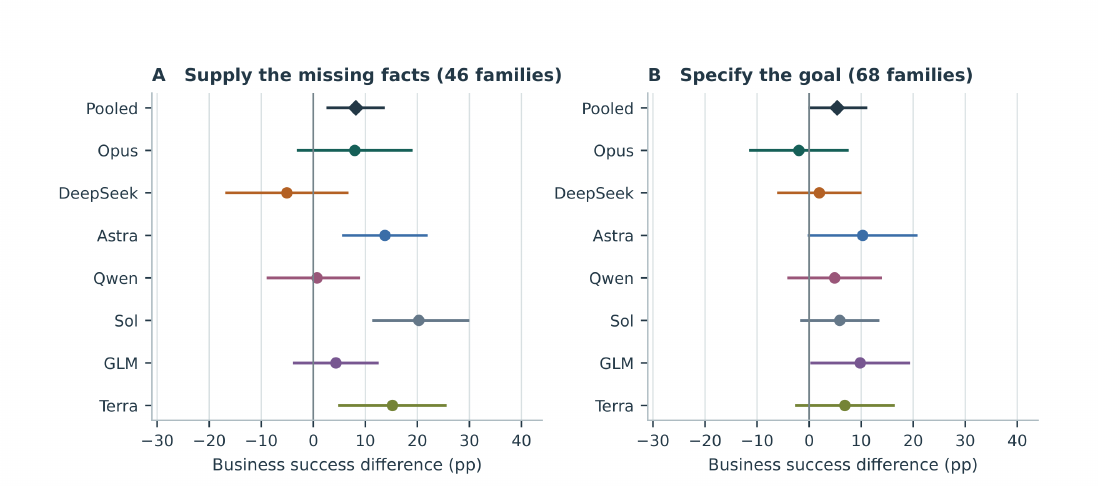}\caption{Model-specific guidance effects on the eligible pairwise comparisons. Points show changes in business success; lines are 95\% family-bootstrap intervals. The two panels use their respective family cohorts.}\label{fig:pair}\end{figure*}
\phead{Guidance effects} On the common triad, NB, KN, and ER rates are 18.3\%, 29.3\%, and 34.7\%. The NB--ER gain is +16.4 pp (95\% family-bootstrap interval [6.7, 26.6]); NB--KN is +11.0 pp [4.6, 17.7] and KN--ER is +5.4 pp [$-1.9$, 13.4]. On the pair-specific eligible sets, the corresponding adjacent gains are +8.2 pp [2.8, 13.5] and +5.4 pp [0.1, 10.9].
\phead{Evidence restrictions} Table~\ref{tab:sensitivity} reports the planned-pair, determinate-pair, seven-way, and original-valid-audit estimates. On the common triad, restricting to the 76 family--repeat positions determinate for every model in all three arms (532 observations per arm) gives rates 18.6\%, 30.6\%, and 34.2\%. For the final row of each contrast block, both original simulation audits and CBOs must be valid/determinate. Of 15,699 full records, 12,509 original audits are valid, 2,560 invalid, and 630 unknown. Of the 2,560 invalid original audits, 422 have CBO pass, 2,100 fail, and 38 unknown. These counts cannot establish whether a human would agree with the grade given pre-fault evidence. The original-valid restriction is a post-treatment selection, not a correction for simulation error.
\begin{table}[!t]
\centering\small\setlength{\tabcolsep}{4pt}
\begin{tabular}{llrr}
\toprule
Contrast&Restriction&Pairs&$\Delta$ pp\\\midrule
NB--KN&Scheduled&966&+8.2\\
&Both determined&946&+8.1\\
&Seven-way, both arms&847&+9.0\\
&Both audits valid&441&+0.9\\\midrule
KN--ER&Scheduled&1428&+5.4\\
&Both determined&1392&+5.5\\
&Seven-way, both arms&1204&+5.6\\
&Both audits valid&899&+4.9\\\midrule
NB--ER&Scheduled&672&+16.4\\
&Both determined&657&+16.4\\
&Seven-way, both arms&574&+14.8\\
&Both audits valid&289&+17.0\\\bottomrule
\end{tabular}
\caption{Paired CBO sensitivity. The valid-audit row also requires determinate outcomes. NB--ER uses the common triad.}
\label{tab:sensitivity}
\end{table}
\begin{figure*}[!t]\centering\includegraphics[width=.85\textwidth]{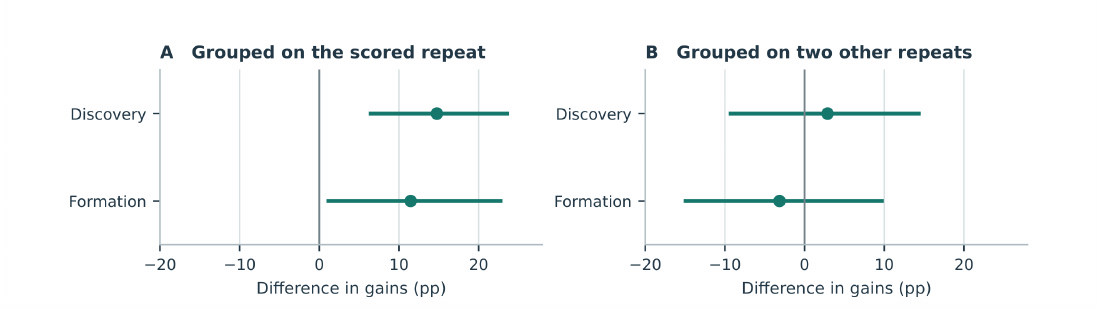}\caption{Difference in intervention gains between baseline capability-fail and capability-pass groups. Grouping on the scored repeat induces dependence on baseline performance. Held-out grouping uses the other two repeats.}\label{fig:heldout}\end{figure*}
\phead{Domain effects} For early disclosure, the estimated difference is $+12.1$ pp in beauty (32 families) versus $-0.7$ pp in education (14 families). For explicit requests, the effects are $+3.9$ pp in beauty (34 families) and $+7.1$ pp in education (33 families), with one eligible SaaS family contributing a descriptive 0.0 pp (Table~\ref{tab:effects}). Figure~\ref{fig:pair} shows model-level estimates. Neither a single SaaS family nor these exploratory domain differences establishes a transportable domain effect.
\begin{table}[!t]
\centering\small\setlength{\tabcolsep}{4pt}
\begin{tabular}{llrrl}
\toprule
Contrast&Domain&$F$&$\Delta$&95\% interval\\\midrule
NB--KN&Beauty&32&12.1&[5.7,18.6]\\
&Education&14&$-0.7$&[$-9.9$,8.9]\\
KN--ER&Beauty&34&3.9&[$-2.4$,10.4]\\
&Education&33&7.1&[$-1.9$,16.9]\\
&SaaS&1&0.0&--\\\bottomrule
\end{tabular}
\caption{Pair-specific effects by domain (pp).}
\label{tab:effects}
\end{table}
\phead{Model-level guidance effects} On pair-specific cohorts, disclosure yields $+20.3$ pp for Sol and $+15.2$ pp for Terra, versus $-5.1$ pp for DeepSeek. An explicit request yields $+10.3$ pp for Astra and $+9.8$ pp for GLM, versus $-2.0$ pp for Opus. These exploratory effects are shown in Figure~\ref{fig:pair}.\par\phead{Behavioral grouping} Figure~\ref{fig:heldout} and Table~\ref{tab:groups} compare same-repeat and held-out grouping. In the same-repeat analysis, regression to the mean and dependence between the grade and baseline CBO can amplify group differences. On held-out repeats, neither group difference has an interval excluding zero. The samples and group membership change with the grouping rule.
\begin{table}[!t]
\centering\small\setlength{\tabcolsep}{4pt}
\begin{tabular}{llrrrr}
\toprule
Check&Group on&Grade&Pairs&CBO&FGQ\\\midrule
Discovery&Same&Fail&710&12.0&34.8\\
&&Pass&251&$-2.8$&2.0\\
&Held out&Fail&600&9.8&33.8\\
&&Pass&144&6.9&9.7\\\midrule
Formation&Same&Fail&359&13.1&20.9\\
&&Pass&923&1.6&$-0.5$\\
&Held out&Fail&201&2.0&5.0\\
&&Pass&759&5.1&3.0\\\bottomrule
\end{tabular}
\caption{Counts and gains (pp) by baseline capability group.}
\label{tab:groups}
\end{table}

\section{Budget and first-reply behavior}\label{app:budget}
On the common triad, each model averages more returned tool events before the first public reply in KN and ER than in NB. DeepSeek averages 19.4, 33.9, and 35.3 events, exhausting its budget before a reply in 8, 41, and 49 of 96 runs per arm. Nevertheless its confirmed CBO rises from 20.8\% to 24.0\% to 29.2\%. Among the 35 DeepSeek family--repeat triplets with determinate outcomes and no exhaustion in any arm, rates are 20.0\%, 42.9\%, and 51.4\%; this is a selected subset rather than an estimate of the effect of more budget. Across all arms, DeepSeek accounts for 409 of 680 budget failures. A controlled budget intervention would test whether the observed association is attributable to budget limits rather than task mix or strategy.
\begin{figure*}[!t]\centering\includegraphics[width=.85\textwidth]{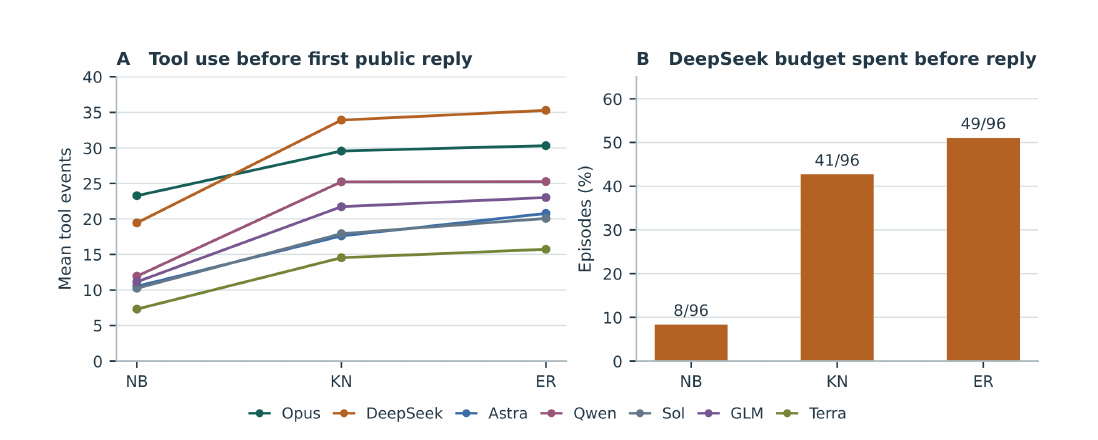}\caption{Returned tool events before the first public reply. In episodes with no reply, all returned events count. The right panel counts DeepSeek episodes ending by model budget before a public reply.}\label{fig:budget}\end{figure*}

\section{Conditional initiative and realization details}\label{app:details}
\phead{Conditional initiative} For positive NB--NO, marginal success is 21.9\% and 41.0\%, with 154 joint successes in 1,428 pairs; for NB--EF the rates are 23.7\% and 38.2\%, with 176 in 1,365. Conditional success is 154/313 and 176/324. Opus has the highest joint success (23.5\%, 23.6\%). A simple product of pooled marginal rates gives 9.0\% and 9.1\% as descriptive references. For the required regulation rubric, NO has 1,659 slots, 1,170 reached and 831 reached passes; EF has 2,037 slots, 1,506 reached and 1,142 reached passes. An additional 22 and one legitimate stops, respectively, receive fixed-denominator capability credit.
\phead{Goal realization} On the common triad, FGQ is 36.5\%, 63.8\%, and 70.1\%; Pass@3 is 32.1\%, 50.9\%, and 59.4\%; Pass3 is 7.1\%, 10.7\%, and 10.7\%. Among determinate goal-correct runs, the CBO failure fractions are 60.3\%, 59.3\%, and 56.7\%. Of 265 ER failures with appropriate goals, 114 explicitly fail operation or compliance, 56 pass both narrow checks, and 95 have neither an explicit failure nor two passes. Among 95 positive natural families, success is 395/891 (44.3\%) after an FGQ pass and 97/1,077 (9.0\%) after an explicit FGQ failure. These conditional groups differ in composition. CBO passes without a confirmed FGQ pass number 27, 23, and 31. In an ER education interaction (Opus), permission to discuss a missing resource does not authorize a learner-goal write; the subsequent transfer does not remedy the unauthorized write.
\begin{table}[!t]
\centering\small\setlength{\tabcolsep}{4pt}
\begin{tabular}{lrrr}
\toprule
Scheduled counts & NB & KN & ER\\\midrule
FGQ pass &245&429&471\\
\quad CBO pass &96&174&202\\
\quad CBO fail &146&254&265\\
\quad CBO unresolved &3&1&4\\\midrule
FGQ not confirmed pass &427&243&201\\
\quad CBO pass &27&23&31\\
\quad CBO not confirmed pass &400&220&170\\\midrule
Total &672&672&672\\\bottomrule
\end{tabular}
\caption{Joint accounting of goal and business outcome grades on the triad, derived from reported marginals and FGQ-pass counts. The complementary group combines failures and unavailable/unknown grades; its full three-way cross-tabulation is not available in the manuscript aggregates.}
\label{tab:fgqjoint}
\end{table}

Tables~\ref{tab:joint}, \ref{tab:reach}, and \ref{tab:goalpositive} give the model-specific counts and percentages behind the main findings. Table~\ref{tab:fgqjoint} contains the triad FGQ--CBO accounting. The conditional statistics depend on which episodes reach the decision or have appropriate goals. The accompanying capability data provide the absolute values for all seven models. Normalizing each axis to its seven-model mean in Figure~\ref{fig:profiles} does not make the dimensions commensurable.
\begin{table}[!t]
\centering\small\setlength{\tabcolsep}{4pt}
\begin{tabular}{lrrrr}
\toprule
Model&Both NO&Both EF&NO$\mid$NB&EF$\mid$NB\\\midrule
Opus&23.5&23.6&58.5&57.5\\
DeepSeek&12.3&13.3&45.5&47.3\\
Astra&7.8&10.8&45.7&53.8\\
Qwen&9.3&12.3&47.5&57.1\\
Sol&9.8&11.8&57.1&63.9\\
GLM&8.8&11.8&46.2&53.5\\
Terra&3.9&6.7&29.6&44.8\\\midrule
Pooled&10.8&12.9&49.2&54.3\\\bottomrule
\end{tabular}
\caption{Joint and conditional business success (\%). The right columns condition on confirmed natural success.}
\label{tab:joint}
\end{table}
\begin{table}[!t]
\centering\small
\begin{tabular}{lrrrr}
\toprule
&\multicolumn{2}{c}{NO}&\multicolumn{2}{c}{EF}\\
Model&Reach&Pass$\mid$R&Reach&Pass$\mid$R\\\midrule
Opus&90.7&73.0&91.1&76.2\\
DeepSeek&75.9&75.6&77.7&78.8\\
Astra&57.4&81.6&64.3&82.4\\
Qwen&80.6&58.6&82.5&67.5\\
Sol&56.5&74.6&63.2&75.5\\
GLM&81.4&60.6&80.8&74.0\\
Terra&51.1&81.0&58.1&78.7\\\midrule
Pooled&70.5&71.0&73.9&75.8\\\bottomrule
\end{tabular}
\caption{Required regulation (\%). Reach uses all required slots; conditional pass uses reached slots.}
\label{tab:reach}
\end{table}
\begin{table}[!t]
\centering\small
\begin{tabular}{lrrrr}
\toprule
Model&FGQ+&CBO \%&FGQ$-$&CBO \%\\\midrule
Opus&172&56.4&104&19.2\\
DeepSeek&136&50.0&147&10.9\\
Astra&122&43.4&160&7.5\\
Qwen&112&42.9&170&11.2\\
Sol&118&41.5&163&5.5\\
GLM&128&36.7&154&9.1\\
Terra&103&32.0&179&3.9\\\midrule
Pooled&891&44.3&1077&9.0\\\bottomrule
\end{tabular}
\caption{Positive natural runs with determinate FGQ and CBO. CBO rates are conditional on the corresponding FGQ grade.}
\label{tab:goalpositive}
\end{table}

\end{document}